\documentclass{article}
\usepackage{spconf,amsmath,graphicx,booktabs,hyperref}
\usepackage{fontspec}
\usepackage{tikz}
\usetikzlibrary{arrows.meta}
\ninept
\title{Appearance and Voice-Attribute Embeddings for Cross-Lingual
Face--Voice Association}

\name{Min-Yu Tsai, Chung-Che Wang$^{\ast}$}
\address{Department of Electrical Engineering, Yuan Ze University, Taoyuan, Taiwan\\
$^{\ast}$Corresponding author: geniusturtle6174@gmail.com, ccwang6174@saturn.yzu.edu.tw}

\begin{document}
\maketitle

\begin{abstract}
We describe our system for the Face--voice Association across LAnguages and
Gender (FLAG) 2027 Challenge. We keep the baseline FOP network and change its
inputs and training recipe: besides the official identity embeddings, a second
group of models uses CLIP image embeddings and self-supervised WavLM hidden
states, which may keep attributes shared by faces and voices. The score
averages ten seeds per group plus a fixed gender-consistency term on
no\_gender trials. The average equal error rate is 28.24\% on development
(baseline 36.92\%) and 33.70\% on evaluation (baseline 35.32\%), where only the
no\_gender tracks improve. Submitted code:
\url{https://github.com/Daniel-Tsai-9487/flag2027-face-voice}.
\end{abstract}

\begin{keywords}
face--voice association, cross-modal verification, multilingual, ensemble
\end{keywords}

\begin{figure*}[t]
\centering
\begin{tikzpicture}[x=1mm,y=0.83mm,
 every node/.style={font=\fontsize{8}{9}\selectfont,align=center,inner sep=0pt,outer sep=0pt},
 flow/.style={-{Latex[length=1.3mm,width=1.1mm]},line width=0.55pt},
 gflow/.style={flow,dashed},
 train/.style={line width=0.5pt,densely dotted},
 foprect/.style={draw=red!75!black,line width=0.7pt,dash pattern=on 1.6pt off 1pt,rounded corners=1mm},
 opbox/.style={draw,line width=0.5pt,rounded corners=0.7mm}]
\def\faceicon#1#2{\begin{scope}[shift={(#1,#2)}]
  \draw[line width=0.5pt,rounded corners=0.5mm] (-3,-3.1) rectangle (3,3.1);
  \draw[line width=0.45pt] (0,0.7) circle (1.35);
  \draw[line width=0.45pt] (-2.2,-3.1) .. controls (-1.8,-0.9) and (1.8,-0.9) .. (2.2,-3.1);
 \end{scope}}
\def\waveicon#1#2{\begin{scope}[shift={(#1,#2)}]
  \foreach \i/\h in {0/0.5,1/1.2,2/2.4,3/1.4,4/2.9,5/1.8,6/0.8,7/2.2,8/1.1,9/0.5}
    \draw[line width=0.55pt] (-2.9+0.64*\i,-\h) -- (-2.9+0.64*\i,\h);
 \end{scope}}
\def\netstack#1#2#3{\begin{scope}[shift={(#1,#2)}]
  \foreach \i/\h in {0/3.1,1/2.7,2/2.3,3/1.9,4/1.5}
    \draw[line width=0.35pt,fill=#3] (1.15*\i,-\h) rectangle (1.15*\i+0.85,\h);
 \end{scope}}
\def\units#1#2#3{\foreach \k in {-2.25,-0.75,0.75,2.25}
   \draw[line width=0.35pt,fill=#3] (#1,#2+\k) circle (0.66);}
\node at (4,3.4) {Input};
\node at (24,3.4) {Frozen encoder};
\node at (49,3.4) {Embedding};
\node at (63,3.4) {FC 128-d};
\node at (93,3.4) {Association network (one FOP per group)};
\def\grouprows#1#2#3#4#5#6#7{%
  \faceicon{4}{#1}\waveicon{4}{#2}
  \netstack{11}{#1}{blue!35}\netstack{11}{#2}{red!35}
  \node[anchor=west] at (18.2,#1) {#4};
  \node[anchor=west] at (18.2,#2) {#6};
  \node[opbox,minimum width=10mm,minimum height=5mm] at (49,#1) {#5};
  \node[opbox,minimum width=10mm,minimum height=5mm] at (49,#2) {#7};
  \foreach \y in {#1,#2} {\draw[flow] (7.4,\y)--(10.6,\y); \draw[flow] (41.5,\y)--(44,\y); \draw[flow] (54,\y)--(61.2,\y);}
  \units{63}{#1}{blue!55}\units{63}{#2}{red!55}
  \path[foprect] (58,{(#1)+4.4}) rectangle (116.5,{(#2)-4.4});
  \node[opbox,minimum width=6.4mm,minimum height=4.6mm] (lf#3) at (70.5,#1) {L2};
  \node[opbox,minimum width=6.4mm,minimum height=4.6mm] (lv#3) at (70.5,#2) {L2};
  \draw[flow] (64,#1)--(lf#3.west); \draw[flow] (64,#2)--(lv#3.west);
  \node[opbox,fill=yellow!30,minimum width=14mm,minimum height=12mm] (ds#3) at (107.5,{((#1)+(#2))/2}) {distance\\[1pt]$\lVert\mathbf{f}'-\mathbf{v}'\rVert_2$};
  \draw[flow] (lf#3.east)--(100.5,#1);
  \draw[flow] (lv#3.east)--(100.5,#2);
  \node[opbox,train,fill=black!8,minimum width=10.5mm,minimum height=4.8mm] (fu#3) at (80.5,{((#1)+(#2))/2}) {fusion};
  \draw[flow,train] (75,#1) |- ([yshift=1mm]fu#3.west);
  \draw[flow,train] (75,#2) |- ([yshift=-1mm]fu#3.west);
  \node[opbox,train,minimum width=11.5mm,minimum height=4.8mm] (ls#3) at (93.3,{((#1)+(#2))/2}) {CE+OPL};
  \draw[flow,train] (fu#3.east)--(ls#3.west);
  \node[text=red!75!black] at (88,{(#1)+2.3}) {\textbf{FOP} #3, $\times$10 seeds};
}\grouprows{-3.6}{-13.4}{A}{VGGFace}{4096}{ECAPA-TDNN}{192}
\grouprows{-24.2}{-34}{B}{CLIP ViT-B/16}{512}{WavLM Base+}{768}
\node[opbox,minimum width=14mm,minimum height=30mm] (mean) at (127,-18.8) {mean of\\20\\distances\\[3pt]$d$};
\draw[flow] (dsA.east) -- (120,-8.5);
\draw[flow] (dsB.east) -- (120,-29.1);
\faceicon{4}{-43.6}\waveicon{4}{-51}
\netstack{11}{-43.6}{black!22}\netstack{11}{-51}{black!22}
\node[anchor=west] at (18.2,-43.6) {InsightFace genderage};
\node[anchor=west] at (18.2,-51) {WavLM Base+ SV};
\node[opbox,line width=1pt,minimum width=10mm,minimum height=4.6mm] (lr) at (53,-51) {LR};
\draw[gflow] (7.4,-43.6)--(10.6,-43.6); \draw[gflow] (7.4,-51)--(10.6,-51);
\draw[gflow] (41.5,-51)--(lr.west);
\node[opbox,dashed,minimum width=40mm,minimum height=9mm] (mm) at (94,-47.3) {gender mismatch\\$m=p_f(1{-}p_v)+(1{-}p_f)\,p_v$};
\draw[gflow] (47,-43.6) -- node[above=0.6mm]{$p_f$} (74,-43.6);
\draw[gflow] (lr.east) -- node[above=0.6mm]{$p_v$} (74,-51);
\node[opbox,line width=0.8pt,minimum width=34mm,minimum height=18mm] (sc) at (159,-18.8) {\textbf{trial score}\\[3pt]gender list: $d$\\[1pt]no\_gender list:\\$d+0.1\,m$};
\draw[flow] (mean.east)--(sc.west);
\draw[gflow] (mm.east) -| (sc.south);
\end{tikzpicture}%
\caption{System overview, after Fig.~1 of~\cite{saeed2022fop}. Dotted: training only; dashed: gender term, no\_gender only; LR: logistic regression.}
\label{fig:arch}
\end{figure*}
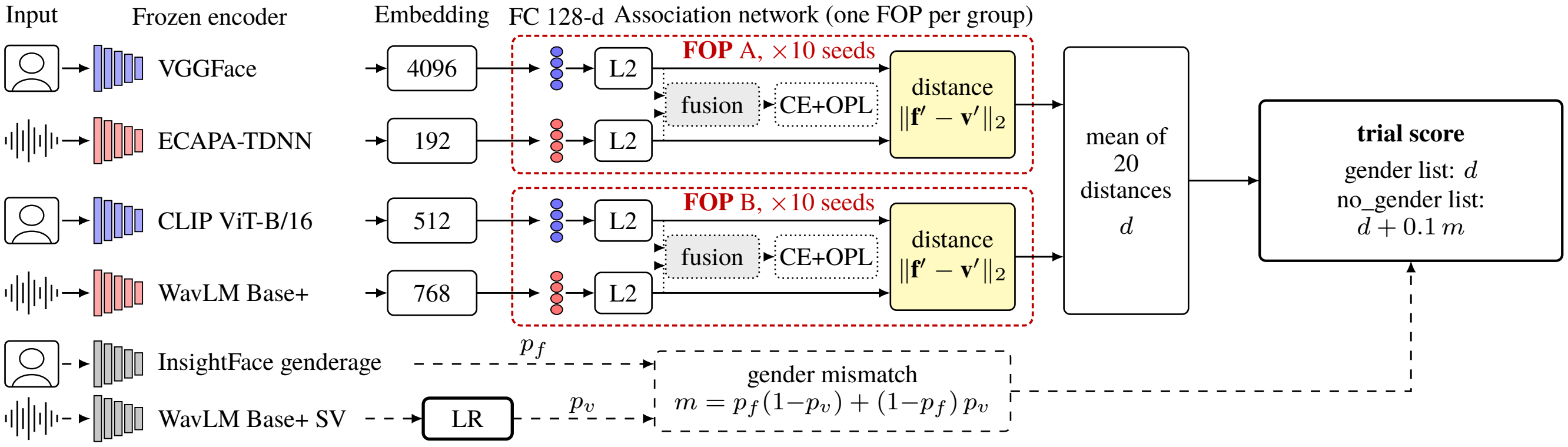

\section{Introduction}
\label{sec:intro}
Face--voice association asks whether a face and a voice belong to the same
person. Earlier work learned a joint space for cross-modal
matching~\cite{nagrani2018seeing,nagrani2018pins,nawaz2019dlsl}, mapped both
modalities to shared covariates such as gender~\cite{wen2019dimnet}, used one
shared branch~\cite{saeed2023sbnet}, or fused two branches under an orthogonal
projection constraint (FOP)~\cite{saeed2022fop}. FOP has since been
revisited~\cite{hannan2025rfop,moscati2026mcs}, and PAEFF aligns the embedding
spaces before gated fusion~\cite{hannan2025paeff}. The FAME 2024 and 2026
challenges addressed multiple languages~\cite{fame2024,fame2026}.
FLAG 2027~\cite{flag2027plan} adds control of gender: negatives are either
unrestricted (no\_gender) or share the gender of the positive speaker (gender),
on English (heard) and Bangla (unheard) speech. We ask whether a small network gains when identity embeddings are
complemented by embeddings that keep soft biometric attributes.
\section{Methodology}
\label{sec:system}
\subsection{Input embeddings}
All encoders are public pretrained models used frozen (Fig.~\ref{fig:arch}).
\textbf{Group A (identity)} uses the embeddings released with the challenge:
4096-d VGGFace faces~\cite{parkhi2015vggface} and 192-d ECAPA-TDNN
voices~\cite{desplanques2020ecapa}.
\textbf{Group B (attributes)} uses other networks and weights, since the
identity-trained group~A encoders may suppress attributes such as age or
accent that a face and a voice may share. For faces
we take the projected 512-d image embedding of CLIP ViT-B/16~\cite{radford2021clip}, pretrained on image--text
pairs, applied to the whole $224\times224$ head-and-shoulder crop without
detection or alignment. For voices we take WavLM
Base+~\cite{chen2022wavlm}, pretrained by self-supervision on Libri-Light,
GigaSpeech and VoxPopuli: the outputs of its 12 transformer layers are
averaged over time and then over layers (768-d; 16\,kHz mono, at most 20\,s).
Every input dimension is standardized with training-speaker mean and standard
deviation.

\subsection{Network}
We use the baseline FOP network~\cite{saeed2022fop} unchanged. Groups A and B
share this architecture (only input sizes differ) but no weights. Each modality
passes a linear layer to 128 dimensions, batch normalization, ReLU, dropout
(0.5) and L2 normalization. With $\mathbf{f},\mathbf{v}$ these outputs, let
$\mathbf{f}'=\tanh\mathbf{f}$ and $\mathbf{v}'=\tanh\mathbf{v}$. A small network
on $[\mathbf{f},\mathbf{v}]$ with a sigmoid output gives a gate $\mathbf{k}$,
and $\mathbf{z}=\mathbf{k}\odot\mathbf{f}'+(1-\mathbf{k})\odot\mathbf{v}'$ feeds
an identity classifier. The loss is cross-entropy plus 2.0 times the orthogonal
projection loss~\cite{ranasinghe2021opl}, here $(1-s_{+})+0.7\,s_{-}$, where
$s_{+}$ is the mean cosine similarity of same-speaker pairs of
$\mathbf{z}$ in a batch and $s_{-}$ the mean absolute cosine similarity of
different-speaker pairs. At test time a model returns
$\lVert\mathbf{f}'-\mathbf{v}'\rVert_2$.

\subsection{Training and ensemble}
Compared with the baseline we standardize the inputs and raise the Adam
learning rate from $10^{-5}$ to $10^{-4}$ (weight decay 0.01, batch 128,
Xavier initialization, one shuffle, last incomplete batch dropped). Ten
speakers (5 per gender; 907 samples) are first held out. Each held-out voice
gets one positive and one negative face, with a same-gender negative for the
gender track. The equal error rate (EER) is our validation criterion, not a
loss: training stops when the mean of the two validation EERs (no\_gender,
gender) has not improved by 0.05 points for 20 epochs (at most 200); the model
is then retrained on all 70
speakers for the selected number of epochs, 14--69 for group B and 9--45 for
group A. Single runs vary by several points, so we average ten seeds per group.

\subsection{Gender-consistency term}
For no\_gender trials only, Eq.~\eqref{eq:gender} adds a fixed term to the
ensemble distance $d$:
\begin{equation}
\label{eq:gender}
d' = d + \lambda m,\quad m = p_f(1-p_v) + (1-p_f)\,p_v,
\end{equation}
where $d'$ is the final score, $p_f$ is the male probability of the face from
the frozen InsightFace genderage model~\cite{insightface} on the largest face
found by SCRFD~\cite{guo2022scrfd} (else the whole image), and $p_v$ that of the voice from a logistic
regression ($C=0.1$) trained on training-set embeddings of WavLM Base+ SV
(speaker verification), an x-vector model~\cite{snyder2018xvector} fine-tuned on
VoxCeleb1~\cite{nagrani2017voxceleb}. $\lambda$ was chosen from
$\{0, 0.05, 0.1, 0.2, 0.3, 0.5, 1\}$ on the held-out speakers: the no\_gender
EER was 18.74\% for $\lambda=0$ and 18.63\% for both 0.05 and 0.1, a tie from
which we took 0.1, using no development score.

\section{Data}
\label{sec:data}
We use MAV-Celeb~v4~\cite{nawaz2021mavceleb,flag2027plan}. The official
training list has 70 English speakers (40 male, 30 female) and 6{,}485
face--voice samples (2--226 per speaker); all are used, with the official
gender labels. The four lists (NG-En, NG-Bn, G-En,
G-Bn) contain 1{,}008, 1{,}406, 982 and 1{,}468 development trials and 392,
802, 416 and 716 evaluation trials. We use no external training data, no
augmentation and no Bengali speech for training or adapting any model.

\section{Results}
\label{sec:results}
\begin{table}[t]
\centering
\caption{EER (\%). NG: no\_gender, G: gender, En/Bn: English (heard)/Bangla
(unheard). Face/voice (seeds); bold: block best.}
\label{tab:dev}
\vspace{4pt}
\setlength{\tabcolsep}{2pt}
\begin{tabular}{lccccc}
\toprule
System & NG-En & NG-Bn & G-En & G-Bn & Avg. \\
\midrule
\multicolumn{6}{l}{\emph{Development set}} \\
Baseline~\cite{flag2027plan} & 32.54 & 38.12 & 32.99 & 44.01 & 36.92 \\
VGGFace / ECAPA (5) & 26.39 & 30.44 & 30.75 & 40.74 & 32.08 \\
CLIP / ECAPA (5) & 26.59 & 25.04 & 41.14 & 40.05 & 33.20 \\
VGGFace / WavLM (5) & 27.78 & 33.57 & 37.07 & 44.41 & 35.71 \\
CLIP / WavLM (5) & 22.22 & \textbf{24.32} & 33.81 & 39.65 & 30.00 \\
CLIP / WavLM (10) & 22.22 & 24.47 & 33.40 & 39.10 & 29.80 \\
Ensemble A+B (10+10) & 22.02 & 24.75 & \textbf{30.55} & \textbf{36.38} & 28.43 \\
\,+ gender term (final) & \textbf{21.43} & 24.61 & \textbf{30.55} & \textbf{36.38} & \textbf{28.24} \\
\midrule
\multicolumn{6}{l}{\emph{Evaluation set}} \\
Baseline~\cite{flag2027plan} & 29.10 & 32.90 & \textbf{39.40} & \textbf{39.90} & 35.32 \\
Final system & \textbf{28.57} & \textbf{21.70} & 43.75 & 40.78 & \textbf{33.70} \\
\bottomrule
\end{tabular}
\end{table}

\textbf{Development.} With the official embeddings, our recipe and five seeds
reach 32.08\% (Table~\ref{tab:dev}). Replacing one modality by its group B
embedding is worse on average (33.20, 35.71), but replacing both gives 30.00\%,
mainly through the no\_gender lists. Other 10-seed groups ensembled with group A
did not improve on 28.24\%: group B with a contrastive loss (28.50), CLIP
ViT-L/14 with WavLM Large (29.09), and that group plus group B (28.79).
ArcFace~\cite{deng2019arcface}, WavLM SV inputs, triplet loss and cosine
scoring did not help on held-out speakers.
\textbf{Evaluation.} The final system (33.70\% vs.\ 35.32\% for the baseline)
is better on NG-En and NG-Bn (by 0.5 and 11.2 points) and worse on G-En and
G-Bn (by 4.4 and 0.9). G-En moves from 30.55\% on development to 43.75\%; no
other configuration was scored there, so component effects are unknown.
\begin{table}[t]
\centering
\caption{Post-hoc 5-fold speaker CV, EER (\%). Top: 3 seeds per group. Bottom:
change from single B models (2 seeds), $\pm$ s.e.; $+$ is worse.}
\label{tab:cv}
\vspace{4pt}
\setlength{\tabcolsep}{3pt}
\begin{tabular}{lcc}
\toprule
 & no\_gender & gender \\
\midrule
Group A (3 models) & 27.84 & 37.96 \\
Group B (3 models) & 21.97 & 34.65 \\
A+B (6 models) & 21.65 & 33.83 \\
\midrule
Group B single model & 22.69 & 35.29 \\
Gender direction removed & $+12.95 \pm 1.53$ & $+1.16 \pm 1.10$ \\
Same-gender contrast & $+12.98 \pm 1.25$ & $+2.25 \pm 1.14$ \\
Per-gender, face routed & $+14.72 \pm 0.91$ & $+2.53 \pm 0.80$ \\
Per-gender, voice routed & $+16.19 \pm 1.47$ & $+2.55 \pm 0.74$ \\
Per-gender, averaged & $+12.74 \pm 2.39$ & $+3.57 \pm 1.56$ \\
\bottomrule
\end{tabular}
\end{table}

\textbf{Post-hoc analysis.} After the evaluation we split the 70 training speakers into five gender-stratified folds and trained
for fixed epochs (55 for group B, 32 for group A), without the gender term
(Table~\ref{tab:cv}). To push the model toward within-gender cues, we removed a
gender direction from each input, added a same-gender cross-modal contrastive
term, or trained male and female models (routed by predicted gender, or
averaged). All raised the error, mostly on no\_gender. Under speaker
resampling, one EER has a standard error of roughly 3 (no\_gender) or 5.5
(gender) points, so small ensemble gaps warrant caution.
\section{Conclusion}
\label{sec:conclusion}
The system lowers the baseline average EER by 8.7 points on development but
only 1.6 on evaluation. Much of its no\_gender performance appears to rest on
gender-related cues, and suppressing them did not help within gender.
\section{Compliance}
Trials are scored independently with training statistics only, without score
normalization or calibration. The development leaderboard only chose among
trained candidates; the frozen system was submitted once to evaluation
(Codabench: daniel\_tsai). \textbf{AI use:} Claude (Anthropic) and Codex
(OpenAI) helped write and review code (incl.\ Fig.~\ref{fig:arch}) and draft and
revise all sections; the authors take responsibility.
\clearpage
\bibliographystyle{IEEEbib}
\bibliography{refs_challenge}

\end{document}